\documentclass{article}

\usepackage{microtype}
\usepackage{graphicx}
\graphicspath{{figures/}}
\usepackage{booktabs}
\usepackage{hyperref}
\usepackage{xurl}
\usepackage{style/fancyhdr,style/algorithm,style/algorithmic}
\usepackage[preprint]{style/icml2027}
\makeatletter
\renewcommand{\ICML@preprint}{\textit{Preprint.}}
\makeatother
\hypersetup{pdfsubject={GeoTempo preprint}}
\usepackage{amsmath,amssymb}
\usepackage{placeins}
\usepackage{stfloats}

\newcommand{\SE}{\mathrm{SE}(3)}
\newcommand{\lps}{$\beta$-Li$_3$PS$_4$}
\newcommand{\angstrom}{\text{\AA}}
\newcommand{\MDSeventeenMoleculeColumns}{%
  Aspirin & Benzene & Ethanol
  & \shortstack{Malon-\\aldehyde} & \shortstack{Naph-\\thalene}
  & \shortstack{Salicylic\\acid} & Toluene & Uracil & Macro avg.}
\newcommand{\MDSeventeenBaselineRows}{%
    RF \citep{kohler2020equivariant} & 30.3/44.2 & 12.0/19.4 & 37.4/51.5 & 29.7/45.4 & 16.8/18.5 & 26.1/34.3 & 19.9/24.9 & 23.9/27.2 & 24.51/33.18 \\
    TFN \citep{thomas2018tfn} & 13.3/26.8 & 2.4/4.9 & 20.1/41.4 & 18.4/38.6 & 7.2/9.8 & 11.5/22.3 & 9.0/15.0 & 9.0/15.9 & 11.36/21.84 \\
    $\SE$-Tr. \citep{fuchs2020setransformers} & 29.4/55.6 & 2.7/5.6 & 18.8/35.9 & 21.4/45.6 & 6.9/10.3 & 18.9/31.2 & 10.8/18.4 & 10.7/19.6 & 14.95/27.78 \\
    EGNN \citep{satorras2021egnn} & 26.7/56.4 & 2.4/4.2 & 26.8/40.1 & 39.3/95.8 & 9.5/13.3 & 15.9/34.8 & 20.7/29.4 & 15.4/28.2 & 19.59/37.78 \\
    EqMotion \citep{xu2023eqmotion} & 18.5/24.6 & 2.9/4.3 & 15.2/24.7 & 15.5/24.9 & 7.3/9.2 & 11.0/15.1 & 9.7/12.9 & 8.8/11.6 & 11.11/15.91 \\
    SVAE \citep{xu2022socialvae} & 30.1/42.8 & 11.4/13.3 & 38.7/50.5 & 28.7/43.0 & 12.4/13.5 & 12.2/14.2 & 14.5/17.1 & 14.5/15.6 & 20.31/26.25 \\
    GeoTDM \citep{han2024geotdm} & 10.7/19.3 & 2.3/3.9 & 11.5/20.9 & 10.7/17.6 & 6.4/8.7 & 8.3/12.0 & 8.3/12.1 & 7.4/9.9 & 8.20/13.05 \\
    GeoTDM (all $\to$ each) & 9.1/16.4 & 2.4/4.0 & 10.4/19.1 & 9.7/16.4 & 6.1/9.2 & 7.4/11.4 & 7.3/11.2 & 7.0/10.2 & 7.43/12.24 \\
    LaM-SLidE \citep{sestak2025lamslide} & 5.9/9.8 & 2.1/3.2 & 8.7/16.7 & 7.3/12.4 & 3.7/5.8 & 4.7/7.4 & 4.5/7.5 & 5.0/7.4 & 5.24/8.78 \\}
\newcommand{\MDSeventeenGeoTempoScores}[1][\textbf]{%
  \textbf{2.21/4.05} & #1{1.53/2.70} & \textbf{3.17/6.63} & \textbf{2.87/5.54}
  & \textbf{1.06/1.62} & \textbf{1.58/}#1{2.57} & \textbf{1.38/2.32} & \textbf{1.52/2.38}
  & \textbf{1.915/3.476}}
\icmltitlerunning{GeoTempo}

\begin{document}

\twocolumn[
  \icmltitle{GeoTempo: Causal Equivariant Autoregressive Flows for Geometric Dynamics}
  \begin{icmlauthorlist}
    \icmlauthor{Lingzhi Chen}{jlu,sii}
    \icmlauthor{Xin Xu}{jlu,fudan}
  \end{icmlauthorlist}
  \icmlaffiliation{jlu}{College of Chemistry, Jilin University, Changchun, Jilin, People’s Republic of China}
  \icmlaffiliation{sii}{Shanghai Innovation Institute, Shanghai, People’s Republic of China}
  \icmlaffiliation{fudan}{Fudan Research Center for Chemical Theory, Shanghai Key Laboratory of Molecular Catalysis and Innovative Materials, MOE Key Laboratory of Computational Physical Sciences, Department of Chemistry, Fudan University, Shanghai 200438, People’s Republic of China}
  \icmlcorrespondingauthor{Xin Xu}{xxchem@fudan.edu.cn}
  \icmlkeywords{geometric dynamics, flow matching, molecular dynamics}
  \vskip 0.3in
]
\printAffiliationsAndNotice{}

\begin{abstract}
Ab initio molecular dynamics (AIMD) reveals atomic-scale motion at a
computational cost that limits accessible timescales. Generative models
offer a way to learn dynamics directly from trajectories, but accurately
reproducing the coordinated motion of interacting atoms over successive
generation steps remains challenging. We introduce GeoTempo, an
$\SE$-equivariant autoregressive flow matching framework that combines
equivariant many-body interactions with joint causal spatiotemporal
encoding to capture how local atomic environments evolve together.
During generation, node-wise equivariant attention (NEA) uses the
evolving configuration to combine current spatial features with each
node's own history encoded over a bounded rolling window.
On both MD17 and MD22, GeoTempo reduces macro-average ADE and FDE by
over 60\% relative to LaM-SLidE and GSE-Flow, respectively, and it achieves
competitive performance on CMU MoCap.
In crystalline \lps{}, its 20~ps rollouts reproduce key local structural
features and lithium-transport statistics observed in AIMD.
Our code is available at\newline
{\urlstyle{same}\url{https://github.com/SII-chenlz/GeoTempo}}.
\end{abstract}

\section{Introduction}

Understanding molecular conformational changes and ion migration in
materials requires characterizing the motion of interacting atoms.
Ab initio molecular dynamics (AIMD) obtains interatomic forces from
electronic structure calculations and provides a detailed description of
these processes, at a computational cost that limits accessible system
sizes and timescales \citep{car1985unified}. Machine-learned interatomic
potentials reduce the cost of force evaluations and enable larger
simulations \citep{behler2007generalized,chmiela2017machine}. These
simulations advance trajectories through numerical integration, whose
step size is constrained by fast motions such as bond vibrations.
Reaching longer physical times therefore requires many integration
steps \citep{viguera2026tito}. Generative models offer another route by
learning configurational transitions at a given physical interval
directly from existing trajectories. A single generated transition can
span multiple fine integration steps
\citep{nam2025liflow,viguera2026tito}. Accurately predicting atomic
motion from coordinate histories requires capturing both local many-body
geometry and how interacting atomic environments evolve together.
Similar instantaneous geometries can arise from different patterns of
motion, while recent configurations reveal how neighboring atoms move
relative to one another.

Advances in geometric learning provide a foundation for these models.
Equivariant networks such as EGNN incorporate rotation and translation
symmetries into spatial interaction modeling, so predictions transform
consistently under changes of coordinate frame \citep{satorras2021egnn}.
Temporal models have addressed both individual configurational
transitions and multi-frame trajectories. TITO learns a transition
distribution conditioned on the current configuration and physical time
interval, then uses the sampled configuration to continue the trajectory
\citep{viguera2026tito}. GeoTDM combines equivariant spatial modeling
with temporal attention in a diffusion model of multi-frame geometric
trajectories \citep{han2024geotdm}. LaM-SLidE generates trajectories in
latent space and uses entity identifiers to preserve node correspondence
across frames \citep{sestak2025lamslide}. GSE-Flow studies how historical
geometry interacts with the evolving flow state, using history-conditioned
$\SE$-equivariant flow matching for trajectory prediction \citep{wu2026gse}.

In protein dynamics, ConfRover unifies conformation sampling and
trajectory generation within an autoregressive framework
\citep{shen2025confrover}. STAR-MD uses joint spatiotemporal attention
to incorporate earlier conformations during denoising and retains
their encoded keys and values for all preceding frames in a cache
to support stable long-horizon protein trajectory generation
\citep{shoghi2026star}. Their representations and decoders are tailored
to protein-specific residue geometry and do not directly support
atom-resolved dynamics in general molecules or periodic crystals.

\begin{samepage}
In autoregressive generation, predicted configurations gradually
replace observed ones in the history, allowing early prediction errors
to propagate through subsequent transitions. A central modeling
challenge is how to encode the coordinated motion of interacting atoms
within a finite history and use this information to guide the
generation of each subsequent configuration.\par
\end{samepage}

\begin{figure*}[t]
  \centering
  \includegraphics[width=\textwidth]{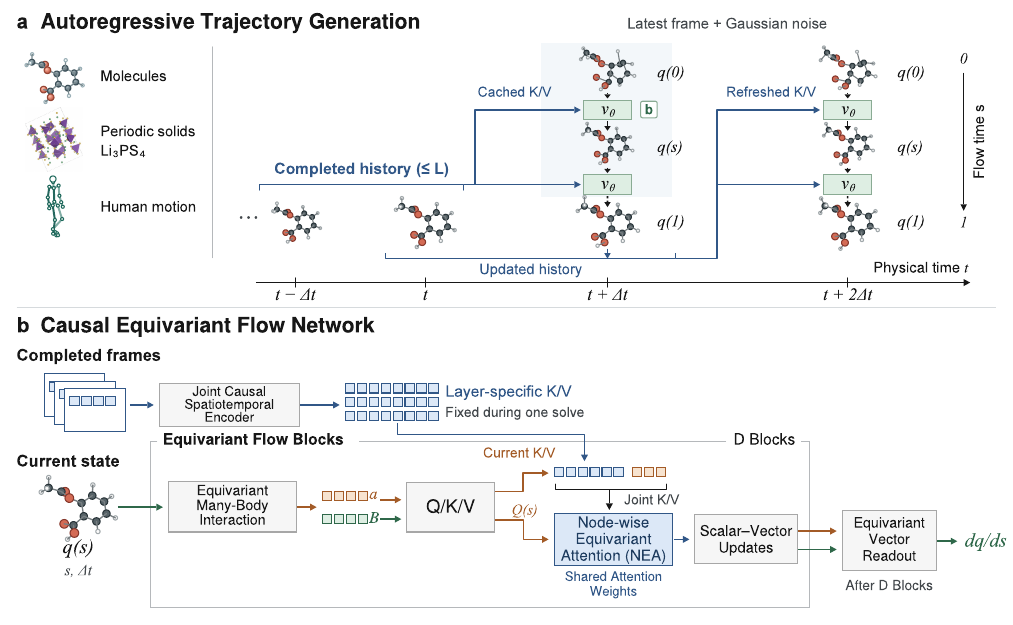}
  \caption{\textbf{Causal equivariant autoregressive flows.}
  (a) One flow solve advances physical time by $\Delta t$. The sampled
  frame enters a history of at most $L$ frames and anchors the next
  solve. (b) The Joint Causal Spatiotemporal Encoder supplies
  layer-specific keys and values that stay fixed within a solve.
  Each flow block applies Equivariant Many-Body Interaction to $q(s)$.
  Node-wise Equivariant Attention (NEA) then combines the encoded
  histories with current-frame features, using the same weights for
  scalar and vector values. Equivariant Vector Readout returns
  $\mathrm dq/\mathrm ds$.}
  \label{fig:overview}
\end{figure*}

We introduce \textbf{GeoTempo}, an $\SE$-equivariant autoregressive
flow matching framework that operates directly on atomic coordinates
(Figure~\ref{fig:overview}). GeoTempo jointly encodes many-body spatial
relationships and temporal information from the recent trajectory
into each atom's history representation. Each atom directly queries only its own encoded history, which already carries information about other atoms. The evolving configuration
guides how the model reads this history, bringing earlier motion and
current geometry together to generate the next configuration.

Our main contributions are as follows.

\begin{itemize}
  \item \textbf{Equivariant autoregressive generation.}
  A single causal encoding pass supports parallel training of next-frame
  transitions across all history prefixes, efficiently reusing
  spatiotemporal representations. A fixed-capacity rolling window supports continued
  generation conditioned on the physical time interval.

  \item \textbf{Many-body spatiotemporal modeling.}
  Equivariant many-body spatial interactions couple the local
  environments of interacting atoms, and joint causal encoding captures
  how these environments evolve together. Node-wise Equivariant
  Attention (NEA) combines each node's encoded history with current
  spatial information through configuration-dependent weights to
  construct an equivariant coordinate vector field.

  \item \textbf{Forecasting accuracy and broad applicability.}
  GeoTempo achieves the lowest ADE and FDE among the methods compared on all eight MD17 molecules
  and seven MD22 systems (Tables~\ref{tab:md17} and~\ref{tab:md22}),
  and performs strongly on CMU MoCap (Table~\ref{tab:cmu}). Its 20~ps
  rollouts in periodic \lps{} reproduce the AIMD P--S radial distribution function (RDF) first-peak position and yield
  estimates of lithium mean squared displacement (MSD) at 10~ps and diffusivity closer to AIMD than those from MACE-MPA-0
  (Figure~\ref{fig:lps} and Table~\ref{tab:lps-main}).
\end{itemize}

\section{Related Work}

\textbf{Equivariant Neural Networks.}\quad
Equivariant networks differ in how they represent directions and
construct many-body geometry. Tensor Field Networks (TFN) and the
$\SE$-Transformer build equivariant operations using spherical harmonics
and tensor features \citep{thomas2018tfn,fuchs2020setransformers}.
PaiNN propagates invariant scalar and equivariant vector features in
Cartesian space so that directional information informs node updates
\citep{schutt2021painn}. MACE combines geometry from multiple neighbors
into higher-body-order messages and distinguishes the roles of message
body order, angular order of equivariant features, and network depth
\citep{batatia2022mace}. These works connect geometric symmetry with the
representation of local many-body relationships. Molecular dynamics
with learned interatomic potentials computes energies and forces at
each configuration and advances the trajectory by numerical integration.
Direct generation from coordinate histories requires modeling how
local environments evolve and how atoms move together. GeoTempo uses
many-body spatial features in joint causal spatiotemporal encoding, so
each node's history captures its own motion and that of neighboring
atoms. During generation, the flow network recomputes spatial interactions
from the evolving configuration.

\textbf{Generative Trajectory Modeling.}\quad
Learning dynamics directly from trajectories involves both the physical
variables being generated and the temporal information used to condition
their evolution. Existing approaches model atomic displacements in
crystalline materials (LiFlow, \citealp{nam2025liflow}) or transitions in
positions together with momenta (FlashMD, \citealp{bigi2025flashmd}) or
velocities (TrajCast, \citealp{thiemann2026trajcast}). Beyond the choice
of dynamical variables, geometric trajectory models represent temporal
dependencies through multi-frame coordinate or latent-space generation
(GeoTDM, \citealp{han2024geotdm}; LaM-SLidE, \citealp{sestak2025lamslide}).
Observed motion also guides the evolving generative state in
history-conditioned approaches (GSE-Flow, \citealp{wu2026gse}; STAR-MD,
\citealp{shoghi2026star}). A complementary direction develops structured
flow priors using conditioned random walks (STFlow, \citealp{brinke2026stflow})
or equivariant Gaussian processes (GP-EquiFlow, \citealp{wang2026gpequiflow}).
GeoTempo focuses on the joint representation of local many-body geometry
and coordinated atomic motion, using causal spatiotemporal encoding to
construct contextualized node histories and NEA to integrate them with
the evolving configuration during autoregressive generation.

\section{Method}
\label{sec:method}

\subsection{Causal Equivariant Autoregressive Flows}
\label{sec:autoregression}

We model geometric dynamics as a sequence of transitions between
configurations, each conditioned on the recent trajectory.
Given a bounded history of atomic
configurations and a specified physical time interval, GeoTempo learns
the distribution of the next joint configuration using an
$\SE$-equivariant coordinate flow. The evolving configuration and the
encoded history jointly determine the vector field, allowing recent
atomic motion and current many-body geometry to guide each transition.

Let $X_t\in\mathbb R^{N\times3}$ denote the positions of $N$ nodes at
physical time $t$, with consistent node identities across frames.
Given the latest $m$ configurations sampled at interval $\Delta t$,
GeoTempo models the conditional distribution of the next configuration
\begin{equation}
\begin{aligned}
\mathcal H_t &= (X_{t-(m-1)\Delta t},\ldots,X_t),
    \qquad 1\le m\le L,\\
X_{t+\Delta t} &\sim p_\theta(\,\cdot\mid\mathcal H_t,C,\Delta t).
\end{aligned}
\label{eq:transition}
\end{equation}
Here $L$ is the history capacity, and $C$ contains node attributes
and, for periodic systems, the simulation cell.

Each transition starts from a Gaussian source centered on the latest
configuration and integrates a conditional coordinate field
(Figure~\ref{fig:overview}a).
\begin{equation}
\begin{aligned}
q(0) &= X_t+\sigma\epsilon,\qquad \epsilon\sim\mathcal N(0,I),\\
\frac{\mathrm dq(s)}{\mathrm ds}
    &=v_\theta\!\left(q(s),s\mid\mathcal H_t,C,\Delta t\right),
      \qquad s\in[0,1].
\end{aligned}
\label{eq:ode}
\end{equation}
The auxiliary flow time $s$ parametrizes the generation of a single
configuration, and the physical interval $\Delta t$ sets the time
between successive configurations. The endpoint $q(1)$ is a joint
sample of all node positions at time $t+\Delta t$. Appending each
sample to the history lets the model repeat the transition to
generate a trajectory.

\subsection{Joint Causal Spatiotemporal Encoder}
\label{sec:encoding}

Two configurations with nearly the same bond length can occur during
stretching or contraction, as the preceding frames reveal.
To capture how interacting nodes move together, the Joint Causal
Spatiotemporal Encoder maps
$\mathcal H_t$ to
$H_t=\mathcal E_\theta(\mathcal H_t,C,\Delta t)$, with a representation
$h_{\tau,i}=(a_{\tau,i},B_{\tau,i})$ for each node $i$ at history
time $\tau$. Here $a_{\tau,i}$ contains invariant scalar channels
and $B_{\tau,i}$ contains equivariant vector channels. The encoder
uses node attributes, relative geometry within each frame, and
each node's displacement from its position in the first retained
frame.

\paragraph{Equivariant Many-Body Interaction.}
The spatial block represents local many-body geometry using invariant
scalar and equivariant vector features. Its message weights are computed
from a four-term additive score combining receiver scalar features,
sender scalar features, edge features, and the projection of sender
vector features onto the edge direction.

The edge update couples the two endpoint environments through a
transverse inner product. For a directed edge $e:j\to i$ with unit
direction $\hat r_e$, let $U_{e,c},Y_{e,c}\in\mathbb R^3$ denote the
vectors in channel $c$ obtained with separately learned receiver and
sender channel projections, respectively. We compute
\begin{equation}
\begin{aligned}
 T_{e,c} &=
 (U_{e,c}\times\hat r_e)^\top(Y_{e,c}\times\hat r_e)\\
 &= U_{e,c}^\top\bigl(I-\hat r_e\hat r_e^\top\bigr)Y_{e,c}.
\end{aligned}
\label{eq:transverse-coupling}
\end{equation}
For the zero-image self-edge, the direction vector is set to zero and the cross-product contraction vanishes. The projector identity in Eq.~\ref{eq:transverse-coupling} applies to unit edge directions.
The projection onto the plane perpendicular to the edge corresponds
to the vector rejection used in ViSNet \citep{wang2024visnet}.
Because the endpoint vectors contain neighborhood information, this
contraction encodes the relative orientation of the two local
environments. The updated edge features enter subsequent message
scoring, allowing atoms in both neighborhoods to influence the
interaction along the edge.

The squared norm of the aggregated vector contains inner products
between messages from different neighbors. The node update uses a
nonlinear function of the norm and inner products between projected
vectors to encode these directional correlations in invariant scalar
features. These spatial updates are applied within each historical
frame and recomputed from the evolving configuration during flow
generation. Appendix~\ref{app:equivariance} provides the complete
scoring and update equations.

\paragraph{Joint Causal Attention.}
Joint causal attention connects these spatial features across nodes and
frames to represent how the local environments change as atoms move
together. For a history token $(\tau,i)$, the visible set
$\mathcal P_\tau$ contains every valid node $j$ in each retained
frame at time $\nu\le\tau$, including the frame at $\tau$. For one
head, scores from invariant scalar queries and keys are normalized
over all pairs $(\nu,j)\in\mathcal P_\tau$. The same weights
$\alpha_{\tau i,\nu j}$ aggregate scalar and equivariant vector
values before output projection.
\begin{equation}
 o_{\tau,i}^{u}
 =\sum_{(\nu,j)\in\mathcal P_\tau}
   \alpha_{\tau i,\nu j} V_{\nu,j}^{u},
 \qquad u\in\{a,B\}.
\label{eq:historyupdate}
\end{equation}
In periodic materials, local many-body environments extend across cell
boundaries and must account for interactions with periodic images.
For periodic systems, the spatial neighborhood includes periodic
images within the cutoff, and displacements across frames are
computed from unwrapped coordinates.

The updated tokens retain their frame and node indices. The spatial
block represents the geometry formed by several neighbors within a
frame, and the joint encoder relates changes in these environments to
motion across the history. The history of a single node can therefore
carry information about the motion of other nodes. During a solve, NEA
uses the evolving configuration to select from those encoded histories
and combine them with current spatial information in the coordinate
vector field.

\subsection{Node-wise Equivariant Attention}
\label{sec:retrieval}

Node-wise equivariant attention (NEA) jointly attends to each current
node's own encoded history and all valid nodes in the current
configuration. Scores from invariant scalar queries and keys are
normalized together, and the resulting weights aggregate scalar and
equivariant vector values.

For each evaluation of $v_\theta$, the flow network rebuilds the
neighborhood graph from $q(s)$. Each flow block then applies
Equivariant Many-Body Interaction on this graph to represent the local
geometry of the evolving configuration.
The updated scalar features of node $i$ supply $Q_i(s)$, and the
updated features of all valid current nodes supply the keys and
values $K^{\rm C}(s),V^{\rm C}(s)$. The history encoder supplies
$K_i^{\rm H},V_i^{\rm H}$ from the visible history of the same node.
Both networks use invariant embeddings of $s$ and $\Delta t$.
The encoder uses $s=1$ for completed frames, and the vector field
uses the current $s$ (Appendix~\ref{app:lag}).

For one head of key width $d_k$, let
$\lambda_i^{\rm H}=Q_i(s)(K_i^{\rm H})^\top$ and
$\lambda_i^{\rm C}=Q_i(s)(K^{\rm C}(s))^\top$ be the two sets of
logits before scaling. NEA normalizes them together and uses the
same weights for scalar ($u=a$) and vector ($u=B$) aggregation.
\begin{equation}
\begin{aligned}
\bigl[\alpha_i^{\rm H},\alpha_i^{\rm C}\bigr]
   &=\operatorname{softmax}\!\left(
       \frac{[\lambda_i^{\rm H},\lambda_i^{\rm C}]}{\sqrt{d_k}}
     \right),\\
o_i^u &= \alpha_i^{\rm H}V_i^{\rm H,u}
        +\alpha_i^{\rm C}V^{\rm C,u}(s).
\end{aligned}
\label{eq:retrieval}
\end{equation}
For an unpadded sample, the softmax is over $m$ history entries
and all $N$ valid current nodes. The layer-specific historical
keys and values stay fixed within one flow solve. Queries,
current keys and values, and the attention weights are recomputed
as $q(s)$ evolves. The shared normalization lets the current
geometry adjust both the total weight assigned to the history
and the distribution of that weight across retained frames.
Figure~\ref{fig:retrieval} in
Appendix~\ref{app:training} illustrates the two sources of
attention inputs.

The aggregated values update the scalar and vector features of
each node. After $D_{\rm F}$ flow blocks, Equivariant Vector Readout
combines the $d_v$ vector channels to give the coordinate field.
\begin{equation}
v_{\theta,i}
  =\sum_{c=1}^{d_v}
    \beta_{i,c}\!\left(a_i^{(D_{\rm F})}\right)
    B_{i,c}^{(D_{\rm F})}.
\label{eq:readout}
\end{equation}
Here $\beta_{i,c}$ are invariant readout coefficients determined
by the final scalar features. The output gives
$\mathrm dq_i/\mathrm ds$ in the original coordinate units.

The invariant attention weights and readout coefficients preserve
the rotation law of the vector channels. For a rigid motion
$g=(R,b)\in\SE$, the field satisfies
\begin{equation}
\begin{aligned}
&v_{\theta,i}\!\left(gq,s\mid g\mathcal H_t,gC,\Delta t\right)\\
&\qquad=R\,v_{\theta,i}\!\left(q,s\mid\mathcal H_t,C,\Delta t\right).
\end{aligned}
\label{eq:equivariance}
\end{equation}
Here $g$ acts on each position as $x_i\mapsto Rx_i+b$. For periodic systems the cell vectors rotate with the
configurations, and node attributes are invariant. Together with the isotropic Gaussian source centered on the latest configuration, this equivariance ensures that the conditional distribution of the generated configuration transforms consistently under rigid motions.
Appendix~\ref{app:equivariance} gives the detailed readout and
the equivariance proof for the field and sampled trajectory.

\subsection{Causal Training and Autoregressive Rollout}
\label{sec:time-stride}

\paragraph{Training.}
We use frame indices here, so $X_k$ denotes the configuration at physical time $t_0+k\Delta t$.
A training clip of $L+1$ frames $(X_0,\ldots,X_L)$ sampled at
interval $\Delta t$ provides $L$ next-frame targets. For
$k=1,\ldots,L$, the prefix $\mathcal H_{k-1}=(X_0,\ldots,X_{k-1})$
conditions the prediction of $X_k$. These prefixes train the same
next-frame model with every history length from one to $L$.
For each target we independently sample $\epsilon_k\sim\mathcal N(0,I)$
and $s_k\sim\mathcal U(0,1)$ and form
\begin{equation}
\begin{aligned}
q_{0,k} &= X_{k-1}+\sigma\epsilon_k,\\
q_{s_k,k} &= (1-s_k)q_{0,k}+s_k X_k .
\end{aligned}
\label{eq:interpolation}
\end{equation}

During training, we perturb the conditioning coordinates to
improve robustness to errors in the rollout history
\citep{shoghi2026star}. We denote the perturbed prefix by
$\widetilde{\mathcal H}_{k-1}$. The source center $X_{k-1}$ and
target $X_k$ use the original coordinates. The derivative of the linear interpolation in Eq.~\ref{eq:interpolation} with respect to flow time is $X_k-q_{0,k}$. With
$\widehat v_k=v_\theta(q_{s_k,k},s_k\mid
\widetilde{\mathcal H}_{k-1},C,\Delta t)$, conditional flow matching
\citep{lipman2023flow} minimizes
\begin{equation}
\mathcal L_{\rm FM}
  =\frac{1}{L}\sum_{k=1}^L\mathbb E\!\left[
      \left\|\frac{\widehat v_k-(X_k-q_{0,k})}{\ell_x}
      \right\|_{\rm valid}^{2}
    \right].
\label{eq:fm}
\end{equation}
The length scale $\ell_x$ normalizes the error. We average the squared
error over all valid Cartesian coordinate components and prediction
targets in the batch.

The causal encoder processes the conditioning frames in one pass.
For target $k$, node $i$ attends to its own encoded history at frames $0,\ldots,k-1$ and to all valid nodes in its own interpolated configuration $q_{s_k,k}$ (see Eq.~\ref{eq:training-masks}). This visibility pattern isolates the
interpolated configurations of different targets and allows all
$L$ losses to be evaluated in parallel.

\paragraph{Rollout.}
Generation starts with $1\le m_0\le L$ observed frames. Each flow
solve advances physical time by $\Delta t$ and adds the generated
configuration to the history. When $m_0<L$, the window grows through
history lengths covered by prefix training. At capacity, it keeps
the most recent $L$ frames. The retained window is re-encoded for
each subsequent solve. The physical interval
$\Delta t$ is fixed within each training clip and each rollout.
Appendix~\ref{app:training} details lag sampling, history
perturbation, and the training and rollout algorithms.

\begin{table*}[!t]
  \caption{\textbf{MD17 molecular forecasting.} ADE/FDE in
  $10^{-2}\,\angstrom$ for 10 observed and 20 predicted frames
  at 5~fs intervals.
  Published per-molecule baseline values are from
  \citet[Table~13]{sestak2025lamslide}. Macro-averages weight the
  eight molecules equally.}
  \label{tab:md17}
  \centering
  \small
  \setlength{\tabcolsep}{2pt}
  \renewcommand{\arraystretch}{1.12}
  \begin{tabular*}{\textwidth}{@{\extracolsep{\fill}}l*{9}{c}@{}}
    \toprule
    Method & \MDSeventeenMoleculeColumns \\
    \midrule
    \MDSeventeenBaselineRows
    \midrule
    \textbf{GeoTempo} & \MDSeventeenGeoTempoScores \\
    \bottomrule
  \end{tabular*}
\end{table*}

\section{Experiments}
\label{sec:experiments}

We evaluate GeoTempo across spatial and temporal scales, covering
molecular trajectory forecasting (\S\ref{sec:molecular-forecasting}),
human motion forecasting (\S\ref{sec:human-motion-forecasting}), and
20~ps rollouts in a periodic solid electrolyte
(\S\ref{sec:periodic-electrolyte}). Ablations on MD17 further examine
how the history design contributes to forecasting accuracy
(\S\ref{sec:history-ablations}).

\textbf{Forecasting protocol.}\quad
We follow LaM-SLidE's MD17 preprocessing, splitting protocol, and forecasting
setup \citep{sestak2025lamslide}. For MD22 and CMU MoCap, we adopt the
forecasting settings and sequence caps reported by GSE-Flow
\citep{wu2026gse}. For these three benchmarks, baseline results are
taken from the corresponding publications. We report average displacement
error (ADE) across predicted frames and final displacement error (FDE)
at the forecast endpoint, averaging each metric over five GeoTempo rollouts per
test clip.
Appendix~\ref{app:protocols} details dataset preparation and evaluation.

\subsection{Molecular Trajectory Forecasting}
\label{sec:molecular-forecasting}

Both molecular benchmarks evaluate 100~fs forecasts. We train a single
GeoTempo model on all eight MD17 molecules and a separate model on all
seven MD22 systems. For each benchmark, we evaluate the same trained
model separately on each system.

\begin{table*}[!t]
  \caption{\textbf{MD22 molecular forecasting.} ADE/FDE in
  $10^{-2}\,\angstrom$ for 10 observed and 10 predicted frames
  at 10~fs intervals.
  Published baseline values are from \citet[Table~2]{wu2026gse},
  including the reported out-of-memory (OOM) entries.}
  \label{tab:md22}
  \centering
  \small
  \setlength{\tabcolsep}{2pt}
  \renewcommand{\arraystretch}{1.12}
  \begin{tabular*}{\textwidth}{@{\extracolsep{\fill}}l*{7}{c}@{}}
    \toprule
    Method & AT--AT & \shortstack{AT--AT--\\CG--CG}
    & \shortstack{Ac--Ala$_3$--\\NHMe} & DHA
    & \shortstack{Buckyball\\catcher}
    & \shortstack{Double-walled\\nanotube} & Stachyose \\
    \midrule
    TFN \citep{thomas2018tfn} & 22.01/35.05 & 24.77/40.66 & 22.61/35.76 & 23.03/37.00 & 16.23/24.44 & 19.84/28.12 & 21.99/33.33 \\
    $\SE$-Tr. \citep{fuchs2020setransformers} & 22.12/34.60 & 24.42/39.59 & 22.46/34.68 & 23.35/36.66 & 15.54/22.90 & 18.81/25.70 & 21.77/31.87 \\
    EGNN \citep{satorras2021egnn} & 21.73/33.46 & 22.47/37.48 & 21.65/34.89 & 20.45/33.23 & 16.07/23.96 & 19.65/28.14 & 20.87/32.30 \\
    FAGNN \citep{puny2022frame} & 13.62/20.90 & 16.45/26.07 & 14.99/22.49 & 17.14/26.74 & 12.67/17.26 & 13.68/17.96 & 17.65/26.93 \\
    EGHN \citep{han2022eghn} & 15.67/25.10 & 16.40/27.44 & 16.87/26.58 & 16.64/27.60 & 13.02/18.35 & 16.91/22.07 & 19.59/30.29 \\
    EqMotion \citep{xu2023eqmotion} & 11.59/18.37 & 12.35/19.86 & 11.90/19.07 & 13.65/22.60 & 15.34/21.43 & 543.58/436.66 & 15.31/24.48 \\
    ESTAG \citep{wu2023estag} & 14.05/23.10 & 15.01/25.19 & 14.24/23.11 & 15.45/25.99 & 11.24/15.91 & 13.67/19.21 & 17.52/27.61 \\
    EGNO \citep{xu2024egno} & 13.58/23.51 & 14.46/25.30 & 15.77/26.79 & 15.67/27.30 & 12.21/18.54 & 15.50/21.87 & 17.71/28.95 \\
    GeoTDM \citep{han2024geotdm} & 27.22/41.76 & 26.25/42.09 & 28.05/43.44 & 28.28/44.07 & 20.79/28.40 & 25.46/35.23 & 29.20/44.49 \\
    PT-EvNet \citep{yu2024ptevnet} & 12.14/20.71 & 14.37/22.46 & 11.55/22.31 & 14.77/24.36 & 10.91/13.42 & OOM & 17.74/26.44 \\
    FMN \citep{huang2026fmn} & 14.61/21.74 & 14.13/21.42 & 16.44/24.79 & 17.28/27.32 & 9.66/11.48 & OOM & 17.53/25.48 \\
    GSE-Flow \citep{wu2026gse} & 9.15/16.32 & 10.35/19.09 & 10.94/19.01 & 11.45/20.86 & 7.52/12.20 & 10.26/15.70 & 14.66/24.39 \\
    \midrule
    \textbf{GeoTempo} & \textbf{3.41/5.50} & \textbf{3.17/4.99} & \textbf{5.11/8.18} & \textbf{5.99/10.08} & \textbf{1.64/2.56} & \textbf{2.12/3.44} & \textbf{5.48/8.53} \\
    \bottomrule
  \end{tabular*}
\end{table*}

\textbf{MD17.}\quad
We use 10 observed frames to predict 20 future frames at 5~fs
intervals for eight molecules with 9--21 atoms
\citep{chmiela2017machine}. GeoTempo achieves the lowest ADE and FDE among the methods compared on all eight
molecules (Table~\ref{tab:md17}). Compared with LaM-SLidE, GeoTempo
reduces macro-average ADE by 63.4\% and FDE by 60.4\%.
On naphthalene, the endpoint error falls from
$0.0580\,\angstrom$ to $0.0162\,\angstrom$, a 72.1\% reduction.

\textbf{MD22.}\quad
GeoTempo ranks first among the methods compared in both
ADE and FDE on all seven systems (Table~\ref{tab:md22}). The MD22
systems contain 42--370 atoms, of which 20--326 are heavy atoms
\citep{chmiela2023accurate}. We predict the positions of these heavy
atoms over 10 future frames from 10 observed frames at 10~fs intervals.
Compared with GSE-Flow, GeoTempo reduces macro-average ADE by
63.8\% and FDE by 66.1\%. On every system, GeoTempo
cuts FDE by more than 50\% compared with the best baseline
for that system. The largest reduction is on the double-walled
nanotube, where the error drops from 0.1570\,\AA{} to
0.0344\,\AA{}, a 78.1\% reduction.

\subsection{Human Motion Forecasting}
\label{sec:human-motion-forecasting}

We use the same architecture to forecast the motion of 31 tracked
joints in CMU MoCap \citep{cmumocap}. We train separate models for
Walk and Basketball, each predicting 10 future frames from 10 observed
frames. GeoTempo achieves the lowest ADE and FDE on Walk and the lowest
ADE and second-lowest FDE on Basketball (Table~\ref{tab:cmu}).

\begin{table}[!ht]
  \caption{\textbf{CMU MoCap forecasting.} ADE/FDE in $10^{-1}$ of
  the benchmark coordinate unit for 10 observed and 10 predicted
  frames. Published reference values are from
  \citet[Table~3]{wu2026gse}.}
  \label{tab:cmu}
  \centering
  \small
  \setlength{\tabcolsep}{2pt}
  \begin{tabular*}{\columnwidth}{@{\extracolsep{\fill}}lrr@{}}
    \toprule
    Method & Walk & Basketball \\
    \midrule
    TFN \citep{thomas2018tfn} & 9.41/11.80 & 103.11/165.93 \\
    $\SE$-Tr. \citep{fuchs2020setransformers} & 54.30/62.40 & 123.72/147.64 \\
    EGNN \citep{satorras2021egnn} & 7.22/10.80 & 99.20/154.53 \\
    FAGNN \citep{puny2022frame} & 3.12/4.42 & 56.32/78.41 \\
    EGHN \citep{han2022eghn} & 6.25/9.11 & 39.94/68.06 \\
    EqMotion \citep{xu2023eqmotion} & 5.85/7.52 & 33.67/\textbf{56.46} \\
    ESTAG \citep{wu2023estag} & 3.27/5.20 & 38.85/67.49 \\
    EGNO \citep{xu2024egno} & 3.63/6.06 & 38.98/73.81 \\
    GeoTDM \citep{han2024geotdm} & 16.66/32.32 & 63.70/108.13 \\
    PT-EvNet \citep{yu2024ptevnet} & 3.24/4.91 & 37.21/76.24 \\
    FMN \citep{huang2026fmn} & 3.03/4.88 & 45.99/79.50 \\
    GSE-Flow \citep{wu2026gse} & 2.59/4.25 & 32.39/57.63 \\
    \midrule
    \textbf{GeoTempo} & \textbf{2.38/3.95} & \textbf{31.25}/57.58 \\
    \bottomrule
  \end{tabular*}
\end{table}

\begin{figure*}[!t]
  \centering
  \includegraphics[width=\textwidth,trim=0 9bp 0 14bp,clip]{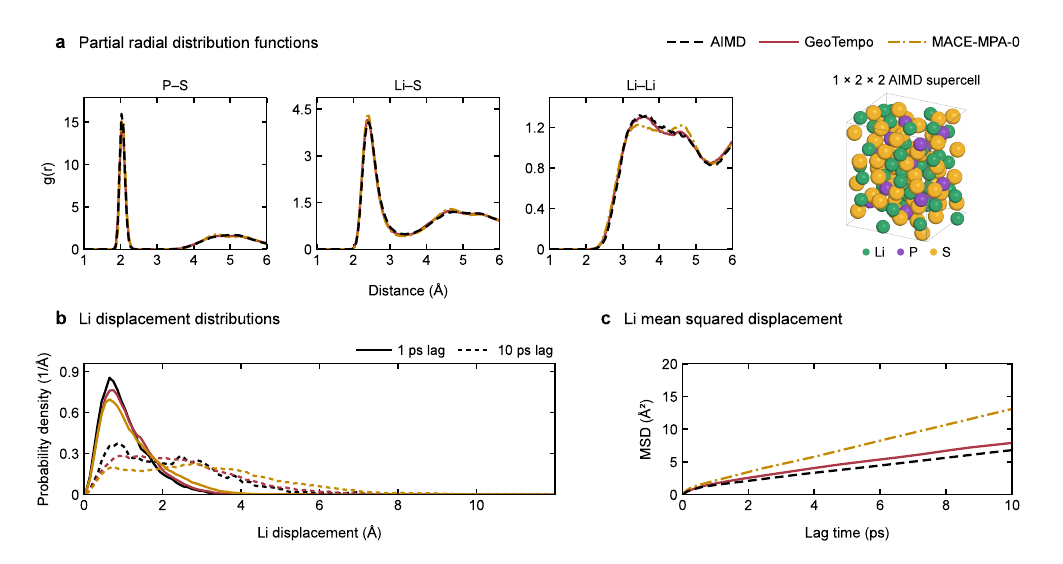}
  \caption{\textbf{Periodic \lps{} trajectories at 700~K.}
  GeoTempo and MACE-MPA-0 each generate three 20~ps trajectories from
  the same AIMD configuration and are evaluated against held-out AIMD
  on the 5~fs reference grid. Curves average the three trajectories
  per model.
  (a) Partial radial distribution functions and a snapshot of the
  128-atom $1\times2\times2$ AIMD supercell. (b) Distributions
  of lithium displacement magnitudes at 1 and 10~ps.
  (c) Lithium mean squared displacement (MSD) over lags up to 10~ps,
  averaged over lithium ions and all valid time origins.}
  \label{fig:lps}
\end{figure*}

\subsection{Periodic Solid Electrolyte}
\label{sec:periodic-electrolyte}

The molecular forecasting benchmarks assess how closely predicted
atomic positions follow reference trajectories over 100~fs. We further
investigate whether GeoTempo can reproduce physically meaningful
structural and transport properties over thousands of successive
autoregressive transitions in a periodic material. Our test system is a 128-atom
$1\times2\times2$ supercell of \lps{} at 700~K. We train
GeoTempo on the first 25,000 frames of the AIMD trajectory
\citep{wood2020trajectories} with a history capacity of $L=8$, sampling
one inter-frame interval from 1 to 50~fs for each training clip.
Starting from the same eight
observed configurations in the held-out segment, we generate three
20~ps trajectories, each comprising 4,000 transitions at 5~fs
intervals.

\textbf{Foundation-potential baseline.}\quad
We further compare GeoTempo with MACE-MPA-0 \citep{batatia2025foundation},
a foundation interatomic potential for materials trained on crystal configurations from MPTrj and sAlex.
We run three independent 20~ps NVT simulations of the same 128-atom
\lps{} supercell at 700~K using the publicly released medium model.
Each simulation starts from the final observed AIMD configuration with
independently sampled Maxwell--Boltzmann velocities.
We evaluate structural and lithium-transport observables for both
methods against held-out AIMD at matched timestamps on the 5~fs grid.
Appendix~\ref{app:periodic} details the data split, trajectory
alignment, simulation protocol, and estimators.

\begin{table}[t]
  \caption{\textbf{Structure and lithium transport in \lps{} at 700~K.}
  Diffusivity $D$ is in $10^{-5}\,\mathrm{cm^2\,s^{-1}}$.
  See Appendix~\ref{app:periodic} for the estimators.}
  \label{tab:lps-main}
  \centering
  \small
  \setlength{\tabcolsep}{2pt}
  \begin{tabular*}{\columnwidth}{@{\extracolsep{\fill}}lrrr@{}}
    \toprule
    Source & \shortstack[r]{P--S first peak\\($\angstrom$)}
      & \shortstack[r]{Li MSD at 10~ps\\($\angstrom^2$)} & $D$ \\
    \midrule
    AIMD & 2.025 & 6.79 & 0.98 \\
    GeoTempo & 2.025 & 7.90 & 1.08 \\
    MACE-MPA-0 & 2.075 & 13.10 & 2.03 \\
    \bottomrule
  \end{tabular*}
\end{table}

\textbf{Structure and lithium transport.}\quad
Trained on 25,000 frames from a single AIMD trajectory, GeoTempo
reproduces the AIMD P--S RDF first-peak position of $2.025\,\angstrom$
in the mean RDF across three 20~ps rollouts at 700~K
\mbox{(Figure~\ref{fig:lps}a)}. Its mean lithium MSD is closer to AIMD than the
MACE-MPA-0 mean at 1, 5, and 10~ps (Figure~\ref{fig:lps}c and Table~\ref{tab:lps-stats}). At a 10~ps lag, the lithium MSD is
$7.90\,\angstrom^2$ for GeoTempo, $6.79\,\angstrom^2$ for AIMD, and
$13.10\,\angstrom^2$ for MACE-MPA-0. The corresponding diffusivities,
estimated from the MSD slopes over 5--10~ps lags, are 1.08, 0.98, and
2.03, respectively, in units of $10^{-5}\,\mathrm{cm^2\,s^{-1}}$
\mbox{(Table~\ref{tab:lps-main})}.

\subsection{Ablations of the History Design}
\label{sec:history-ablations}

We investigate how geometric motion histories should be retained,
encoded, and accessed during autoregressive generation. On MD17, we
vary history capacity, spatiotemporal encoding, history attention, and
training-time history perturbation while retaining the same equivariant
spatial backbone and conditional flow matching formulation.
Appendix~\ref{app:ablations} reports the full per-molecule results and
displacement errors at selected forecast horizons.

\begin{figure}[!t]
  \centering
  \includegraphics[width=.98\columnwidth]{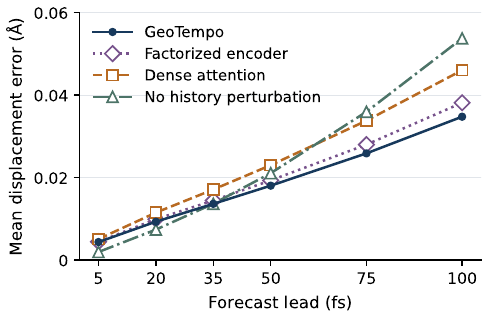}
  \caption{\textbf{MD17 displacement error over the forecast horizon.}
  At each reported forecast horizon, we average displacement errors
  over five sampled trajectories per test clip and over all test clips,
  then average the eight molecule-level errors with equal weight.}
  \label{fig:md17-forecast-leads}
\end{figure}

\begin{samepage}
\textbf{History capacity.}\quad
Both macro-average errors decrease as the history grows from four to
eight to ten frames. The macro-average FDE falls from
$0.05348\,\angstrom$ at four frames to $0.03987\,\angstrom$ at eight
frames and $0.03476\,\angstrom$ at ten frames.

\end{samepage}

\textbf{Joint spatiotemporal encoding.}\quad
We examine whether interactions across atoms and time benefit from
joint modeling. The factorized encoder first applies spatial attention
among atoms within each frame and then causal temporal \mbox{attention} along
each atom's history. Joint causal attention allows each atom to directly
attend to individual atoms across all visible frames. Both variants use
ten-frame histories, have the same number of trainable parameters,
and use NEA during generation. Joint encoding reduces macro-average ADE by
7.2\% and macro-average FDE from 0.03814 to 0.03476\,\AA{}, improving both metrics on seven of the eight
molecules (Table~\ref{tab:ablation}). Its mean displacement error is
lower at all six reported forecast horizons
(Figure~\ref{fig:md17-forecast-leads}).

\textbf{Node-wise equivariant attention.}\quad
Having jointly encoded motion across atoms and time, we investigate
whether each atom still benefits from directly accessing the histories
of all other atoms during generation. Dense Attention permits such
access, whereas NEA restricts direct historical attention to the same atom
while retaining interactions with all atoms in the current configuration.
Both variants use the same joint encoder architecture, geometry-dependent
queries, and joint normalization over historical and current tokens.
NEA reduces macro-average ADE by 22.5\% and FDE by 24.5\%, improving
both metrics on all eight molecules. Its advantage grows over the
rollout, with the gap in mean displacement error reaching
$0.01127\,\angstrom$ at 100~fs (Figure~\ref{fig:md17-forecast-leads}).
Together, these comparisons support jointly encoding coordinated motion
across atoms and time, then using node-wise attention to retrieve the
resulting contextualized histories during generation.
Appendix~\ref{app:efficiency} compares the attention cost.

\textbf{History perturbation.}\quad
To examine the effect of history perturbation, we disable training-time
perturbations to the conditioning histories while keeping the Gaussian
flow source unchanged.
Training with perturbed histories lowers errors at the reported
horizons from 50 to 100~fs, when most conditioning frames come from
the model's own predictions (Figure~\ref{fig:md17-forecast-leads}).
At 100~fs, macro-average FDE falls from $0.05374\,\angstrom$ to
$0.03476\,\angstrom$, a 35.3\% reduction. The model trained
without perturbations performs better at the two earliest reported
horizons.

\section{Conclusion}
We presented GeoTempo, an $\SE$-equivariant autoregressive flow
framework for accurate dynamics generation with a finite rolling
history. Its equivariant spatial block represents local many-body
geometry by coupling the neighborhoods of interacting atoms. Joint
causal spatiotemporal encoding captures how these environments evolve
as atoms move, and NEA combines each node's own encoded history with
many-body features recomputed from the evolving configuration to
generate successive frames.
GeoTempo achieves the lowest ADE and FDE among the methods compared on all 15 systems in MD17 and MD22, with reductions
of over 60\% in both macro-averaged errors relative to LaM-SLidE on MD17 and GSE-Flow on MD22. The MD17 ablations show that joint
spatiotemporal encoding and node-wise history access each improve
rollout accuracy. The same architecture also performs
strongly on human motion forecasting. In periodic \lps{} at 700~K,
GeoTempo generates 20~ps trajectories using an eight-frame rolling
history. The rollouts match the AIMD P--S RDF first-peak position and
yield mean lithium MSD at 10~ps and diffusivity estimates closer to AIMD than those
from MACE-MPA-0.
These results highlight GeoTempo's potential as a general framework
for trajectory prediction and dynamics generation
in molecules and periodic materials.

\textbf{Limitations.}\quad
Although GeoTempo shows close agreement with AIMD in local structural
and lithium-transport statistics, the limited temporal coverage of
the reference trajectories makes it difficult to assess the evolution
of key structural motifs and transitions between distinct structural
states over longer timescales. In addition,
training windows are currently sampled randomly from valid starting
points. Future work will investigate sampling strategies that account
for configurational diversity, temporal redundancy, and structural
changes, aiming to improve data utilization, reduce training cost,
and enhance predictive accuracy and long-horizon generation quality.

\section*{Acknowledgements}
This work was supported by the National Natural Science Foundation of China (Grants 22393911 and 22233002), the Fundamental and Interdisciplinary Disciplines Breakthrough Plan of the Ministry of Education of China (JYB2025XDXM401), and the robotic AI-Scientist platform of the Chinese Academy of Sciences.

\section*{Impact Statement}
GeoTempo contributes to the development of more reliable computational
tools for studying molecular and materials dynamics. Accurate generation
of atomic trajectories can support investigations of structural evolution
and ion transport, with potential applications in the design of solid
electrolytes and other materials for energy storage. We do not identify
ethical or societal concerns specific to the methods and experiments
presented in this work.

\section*{AI Disclosure Statement}
The authors used generative AI tools to assist with code implementation
and debugging, literature exploration, and improving the clarity and
presentation of the manuscript. The authors reviewed and verified the
AI-assisted outputs and take full responsibility for the work.

\bibliographystyle{style/icml2027}
\bibliography{bib/references}

\appendix
\onecolumn
\section{Ablation Studies}
\label{app:ablations}

We evaluate the history design on all eight MD17 molecules. The upper
part of Table~\ref{tab:ablation} reproduces the comparison in
Table~\ref{tab:md17}. The five variants below GeoTempo change the
history capacity, the history encoder, the attention pattern during
generation, or training-time history perturbation.
Every variant predicts the same 20 target frames as the full model.
The attention ablations compare GeoTempo with the Factorized Encoder
and Dense Attention variants. All three models have 4,783,488 trainable
parameters and use the same Q/K/V projection architecture.

\begin{table}[!htbp]
  \caption{\textbf{Full MD17 comparison and history ablations.} ADE/FDE
  in $10^{-2}\,\angstrom$ for 20 forecast frames after the same ten-frame
  observation window. Published per-molecule baseline values are from
  \citet[Table~13]{sestak2025lamslide}. The macro-average
  weights the eight molecules equally. Bold denotes the lowest value
  for each metric.}
  \label{tab:ablation}
  \centering
  \small
  \setlength{\tabcolsep}{2pt}
  \renewcommand{\arraystretch}{1.12}
  \begin{tabular*}{\textwidth}{@{\extracolsep{\fill}}l*{9}{c}@{}}
    \toprule
    Method & \MDSeventeenMoleculeColumns \\
    \midrule
    \MDSeventeenBaselineRows
    \midrule
    \textbf{GeoTempo} ($L=10$) & \MDSeventeenGeoTempoScores[\textnormal] \\
    \midrule
    $L=8$ & 2.29/4.21 & 1.82/3.61 & 3.37/7.09 & 3.43/6.84
      & 1.23/1.94 & 1.60/\textbf{2.56} & 1.66/3.01 & 1.68/2.63 & 2.135/3.987 \\
    $L=4$ & 3.17/6.16 & 2.17/4.27 & 4.16/8.73 & 4.48/9.52
      & 1.74/2.72 & 2.38/4.15 & 2.00/3.43 & 2.34/3.81 & 2.807/5.348 \\
    w/ Factorized Encoder & 2.31/4.30 & \textbf{1.50/2.62}
      & 3.52/7.57 & 3.08/6.02 & 1.21/1.94 & 1.65/2.68
      & 1.54/2.69 & 1.70/2.69 & 2.063/3.814 \\
    w/ Dense Attention & 2.85/5.35 & 1.79/3.18 & 4.17/8.85 & 3.94/7.89
      & 1.33/2.06 & 1.85/2.97 & 1.98/3.64 & 1.86/2.89 & 2.472/4.603 \\
    No history perturbation & 3.14/6.99 & 1.55/2.87 & 4.27/10.27 & 4.00/9.37
      & 1.17/2.27 & 1.92/3.92 & 1.62/3.42 & 1.92/3.88 & 2.447/5.374 \\
    \bottomrule
  \end{tabular*}
\end{table}

\paragraph{History capacity.}
We train separate models with $L=4$, $8$, and $10$. Each rollout starts
at the end of the standard ten-frame observation window and retains its
latest $L$ frames. At the 5~fs evaluation interval these histories span
15, 35, and 45~fs, respectively. The macro ADE/FDE falls from
2.807/5.348 at $L=4$ to 1.915/3.476 at $L=10$ in table units.
Salicylic acid reaches its lowest FDE at $L=8$.

\paragraph{Joint spatiotemporal encoding.}
Within each factorized encoder block, spatial attention first
aggregates scalar and vector values across atoms in each frame. Causal
temporal attention then aggregates the resulting values along each
atom's history. The two stages reuse the layer's projected queries and
keys.

\paragraph{Attention pattern.}
NEA and Dense Attention form queries from the current geometry and
use the same joint causal history encoder architecture. Dense
Attention lets a query attend to every node at every retained time,
increasing the number of historical keys in the shared softmax of
Eq.~\ref{eq:retrieval}. Both models were trained separately with the same
epoch limit of 350. We evaluate both on the same forecast clips.
The fitted node-wise model lowers both
reported errors on each of the eight molecules, with reductions of
22.5\% in macro ADE and 24.5\% in macro FDE.

\paragraph{History perturbations.}
No history perturbation sets $\gamma=0$ during training, so that
the conditioning frames are clean. The Gaussian flow source has
the same scale as in GeoTempo. The full
model's training perturbations and inference procedure are given in
Appendix~\ref{app:training}.

\subsection{Displacement Error over the Forecast Horizon}

Table~\ref{tab:md17-leads} reports the mean displacement error at selected
forecast leads from the same rollouts as Table~\ref{tab:ablation}.
At each lead we average over the five samples and 1,000 test clips
per molecule, then give each molecule equal weight. The final column
is the macro FDE.

The joint encoder yields lower mean displacement error than the
factorized encoder at all six reported forecast leads (Figure~\ref{fig:md17-forecast-leads}). At 100~fs, the respective errors are $0.03476\,\angstrom$ and $0.03814\,\angstrom$.

GeoTempo has lower macro-average displacement error than Dense Attention
at every reported lead. The gap grows from
$0.072\times 10^{-2}\,\angstrom$ at 5~fs to
$1.127\times 10^{-2}\,\angstrom$ at 100~fs.

No history perturbation gives smaller macro errors at 5 and
20~fs. The errors at 35~fs are nearly equal at 1.365 and 1.363 in
table units. GeoTempo has lower errors at 50, 75, and 100~fs,
ending at 3.476 compared with 5.374 when all ten conditioning frames come from model predictions.

\begin{table}[!htbp]
  \caption{\textbf{MD17 displacement errors at selected forecast leads.}
  Each entry averages the displacement error at the indicated time after
  the last observation over eight molecules, in $10^{-2}\,\angstrom$.
  Bold indicates the lowest error at that lead.}
  \label{tab:md17-leads}
  \centering
  \small
  \begin{tabular*}{\textwidth}{@{\extracolsep{\fill}}lrrrrrr@{}}
    \toprule
    Method & 5~fs & 20~fs & 35~fs & 50~fs & 75~fs & 100~fs \\
    \midrule
    \textbf{GeoTempo} ($L=10$) & 0.437 & 0.931 & \textbf{1.363} & \textbf{1.804}
      & \textbf{2.587} & \textbf{3.476} \\
    $L=8$ & 0.447 & 0.998 & 1.478 & 1.982 & 2.907 & 3.987 \\
    $L=4$ & 0.496 & 1.206 & 1.896 & 2.609 & 3.900 & 5.348 \\
    w/ Factorized Encoder & 0.445 & 0.990 & 1.445 & 1.932 & 2.799 & 3.814 \\
    w/ Dense Attention & 0.509 & 1.151 & 1.711 & 2.301 & 3.380 & 4.603 \\
    No history perturbation & \textbf{0.196} & \textbf{0.739} & 1.365 & 2.107 & 3.595 & 5.374 \\
    \bottomrule
  \end{tabular*}
\end{table}

\section{Model and Training Details}
\label{app:training}

\subsection{Hyperparameters and Optimization}

Table~\ref{tab:shared-hparams} lists the settings shared across the
main models. The coordinate length scale is $1\,\angstrom$ for
atomistic systems and five native units for CMU MoCap. The radius
cutoff is $5\,\angstrom$ for MD17, $4\,\angstrom$ for MD22 and
\lps{}, and 10 native units for CMU MoCap. The lag embedding uses
a reference time $t_{\mathrm{ref}}$ of 1~fs for atomistic data and one step in
the model time unit for CMU MoCap.

\begin{table}[!htbp]
  \caption{\textbf{Shared GeoTempo hyperparameters.}
  Table~\ref{tab:training} gives the dataset-specific settings.}
  \label{tab:shared-hparams}
  \centering
  \small
  \begin{tabular*}{\textwidth}{@{\extracolsep{\fill}}lrlr@{}}
    \toprule
    Architecture and sampling & Value & Optimization & Value \\
    \midrule
    Hidden width $d$ & 128 & Optimizer & AdamW \\
    Attention heads & 8 & Training precision & FP32 \\
    History encoder blocks & 4 & Initial learning rate & $10^{-4}$ \\
    Flow blocks & 5 & Weight decay & $10^{-2}$ \\
    Radial basis functions & 64 & Gradient norm clip & 1 \\
    Midpoint steps $S$ per transition & 20 & Weight EMA decay & 0.999 \\
    Clean-history probability $p_{\rm clean}$ & 0.25 & Learning-rate plateau factor & 0.8 \\
    \bottomrule
  \end{tabular*}
\end{table}

The learning-rate schedule monitors validation flow loss using the
exponential moving average (EMA) of the weights. The patience and
learning-rate floor are 15 epochs and $10^{-6}$ for atomistic data,
and 30 epochs and $10^{-5}$ for CMU MoCap. Atomistic runs use an
early-stopping patience of 100 validation checks. We select checkpoints
by EMA validation flow loss for atomistic data and validation rollout
ADE for CMU MoCap. MD22 batches group clips by system. Training uses
four H100 GPUs for MD17 and \lps{}, two H200 GPUs for MD22, and two
H100 GPUs per CMU MoCap subset.

\subsection{Lag and Physical Interval}
\label{app:lag}

Let $a$ denote the spacing of the preprocessed data grid. An integer
lag $r$ selects every $r$-th frame on this grid. For variable-stride
training on MD17 and \lps{}, we draw one lag per clip.
\begin{equation}
\begin{aligned}
u &\sim\operatorname{LogUniform}(r_{\min},r_{\max}+1),\\
r &=\lfloor u\rfloor,\qquad \Delta t=ra .
\end{aligned}
\label{eq:stride}
\end{equation}
This gives intervals of 5 or 10~fs on MD17 and integer intervals of
1--50~fs on \lps{}. MD22 and CMU MoCap use adjacent frames on their
preprocessed grids.

An MLP with a SiLU hidden layer embeds
$(s,\sin(\pi s),\log(\Delta t/t_{\mathrm{ref}}))$ as a scalar feature vector
$c_{s,\Delta t}$, with the reference time $t_{\mathrm{ref}}$ from the previous
subsection. This vector is added to the initial scalar features of
each node in the frame. In each attention block, an affine map of
$c_{s,\Delta t}$ supplies a scale increment $\xi$ and shift $\zeta$.
After the spatial update, the scalar input to the query, key, and
scalar value projections is
\begin{equation}
 a^{\mathrm{att}} =
 (1+\xi)\odot\operatorname{LN}(a)+\zeta .
\end{equation}
Here $\odot$ denotes channel-wise multiplication and
$\operatorname{LN}$ is layer normalization without learned affine
parameters. The history encoder uses $s=1$ for completed frames,
and the flow network uses the current $s$.

\paragraph{Sampling valid training clips.}
The floor operation in Eq.~\ref{eq:stride} assigns the probability
\begin{equation}
 \Pr(r=j)=\frac{\log((j+1)/j)}{\log((r_{\max}+1)/r_{\min})},
 \qquad j=r_{\min},\ldots,r_{\max}.
\end{equation}
This gives greater weight to smaller lags. After drawing $r$, we
sample a system eligible at that lag, then an eligible trajectory
within that system, and then a valid start index. Each choice is
uniform over its eligible set. A stored trajectory of $F$ frames
admits $F-Lr$ starts when $F>Lr$, and a clip from start $j_0$ contains
indices $j_0,j_0+r,\ldots,j_0+Lr$ within that trajectory's split.
For MD17, the probabilities of drawing 5 and 10~fs intervals are approximately 0.631 and 0.369, respectively. Forecasts in Tables~\ref{tab:md17}, \ref{tab:ablation}, and~\ref{tab:md17-leads} use 5~fs intervals.

\begin{table}[!htbp]
  \caption{\textbf{Dataset-specific training settings.}
  Batch size is global across GPUs. The Gaussian source scale
  $\sigma$ and the maximum history perturbation scale $\gamma$ are in
  angstroms for atomistic data and native units for CMU MoCap.}
  \label{tab:training}
  \centering
  \small
  \begin{tabular*}{\textwidth}{@{\extracolsep{\fill}}lrccrrrr@{}}
    \toprule
    Dataset & $L$ & Grid spacing $a$ & Lag $r$ & Batch size
      & Epoch limit & $\sigma$ & $\gamma$ \\
    \midrule
    MD17 & 10 & 5~fs & $\{1,2\}$ & 512 & 350 & 1.0 & 0.05 \\
    MD22 & 10 & 10~fs & 1 & 64 & 350 & 1.0 & 0.05 \\
    \lps{} & 8 & 1~fs & 1--50 & 256 & 500 & 0.1 & 0.05 \\
    CMU MoCap & 10 & 1 frame & 1 & 128 & 500 & 1.0 & 0.01 \\
    \bottomrule
  \end{tabular*}
\end{table}

\FloatBarrier
\subsection{Training and Rollout Algorithms}
\label{app:rollout}

\begin{algorithm}[H]
  \caption{GeoTempo training}
  \label{alg:training}
  \small
  \begin{algorithmic}[1]
    \STATE \textbf{Inputs} Training trajectories and system attributes,
      history capacity $L$, and the settings in Tables~\ref{tab:shared-hparams} and~\ref{tab:training}.
    \STATE Initialize model parameters $\theta$ and their EMA $\bar\theta$.
    \FOR{each training batch}
      \FOR{each clip in the batch}
        \STATE Select $r$ and sample $X_0,\ldots,X_L$ at interval $\Delta t=ra$.
        \STATE For $u=0,\ldots,L-1$, draw $z_u\sim\mathcal U(0,1)$,
          $b_u\sim\operatorname{Bernoulli}(1-p_{\rm clean})$, and
          $\xi_u\sim\mathcal N(0,I)$.
        \STATE Set $\widetilde X_u\gets X_u+\gamma b_u z_u\xi_u$ on valid nodes.
        \STATE Encode $(\widetilde X_0,\ldots,\widetilde X_{L-1})$ with joint causal attention using the visibility set in Eq.~\ref{eq:historyset}.
        \FOR{$k=1,\ldots,L$ in parallel}
          \STATE Draw $\epsilon_k\sim\mathcal N(0,I)$ and $s_k\sim\mathcal U(0,1)$.
          \STATE Set $q_{0,k}\gets X_{k-1}+\sigma\epsilon_k$ and
            $q_{s_k,k}\gets(1-s_k)q_{0,k}+s_kX_k$.
          \STATE Evaluate the flow field at $(q_{s_k,k},s_k)$ with the masks in Eq.~\ref{eq:training-masks}.
        \ENDFOR
      \ENDFOR
      \STATE Average the squared error in Eq.~\ref{eq:fm} over all prediction targets and valid coordinate components in the batch.
      \STATE Take a gradient-clipped AdamW step on $\theta$ and update $\bar\theta$.
    \ENDFOR
    \STATE \textbf{Return} the EMA parameters selected on the validation set.
  \end{algorithmic}
\end{algorithm}
\noindent Only the conditioning frames are perturbed in line~7. Line~11 uses the original source center and target.

\begin{algorithm}[H]
  \caption{GeoTempo autoregressive sampling}
  \label{alg:rollout}
  \small
  \begin{algorithmic}[1]
    \STATE \textbf{Inputs} Initial history $\mathcal H_t$ of length $1\le m_0\le L$,
      EMA parameters $\bar\theta$, system information $C$, capacity $L$,
      physical interval $\Delta t$, horizon $K$, source scale $\sigma$, and midpoint steps $S$.
    \STATE Set $h_s\gets 1/S$ and let $t_k=t+k\Delta t$.
    \FOR{$k=0,\ldots,K-1$}
      \STATE Encode $\mathcal H_{t_k}$ and cache the historical keys and values for this solve.
      \STATE Let $v_k(q,s)=v_{\bar\theta}(q,s\mid\mathcal H_{t_k},C,\Delta t)$
        denote the vector field evaluated with the cached historical keys and values.
      \STATE Draw $\epsilon_k\sim\mathcal N(0,I)$ and set $q^0\gets X_{t_k}+\sigma\epsilon_k$.
      \FOR{$j=0,\ldots,S-1$}
        \STATE $q^{j+1/2}\gets q^j+\tfrac{h_s}{2}v_k(q^j,jh_s)$.
        \STATE $q^{j+1}\gets q^j+h_s v_k\bigl(q^{j+1/2},(j+\tfrac12)h_s\bigr)$.
      \ENDFOR
      \STATE Set $X_{t_{k+1}}\gets q^S$ and append it to $\mathcal H_{t_k}$.
      \STATE Keep the latest $\min(L,m_0+k+1)$ completed frames as $\mathcal H_{t_{k+1}}$.
    \ENDFOR
    \STATE \textbf{Return} $(X_{t_1},\ldots,X_{t_K})$.
  \end{algorithmic}
\end{algorithm}

During Algorithm~\ref{alg:rollout}, the history keys and values stay
fixed within each solve, and the flow rebuilds the current-frame
geometry at both field evaluations of each midpoint step. The next encoder pass uses the
first frame of the retained window as its geometric reference. The
rollout performs $K$ history encodings and $2SK$ field evaluations
with caching enabled. No history perturbation is added during rollout.

\subsection{Causal Training on Trajectory Clips}

The training clip length is $L+1$ for each fitted model. Each clip
supplies $L$ next-frame targets with successively longer causal
histories. For the joint MD17 model, the number of valid starts at the
maximum training lag and the per-epoch draw count are
\[
  N_{\mathrm{valid}}(r_{\max})
  = \sum_{m=1}^{8}\sum_{c\in\mathcal C_m}
  \max\{0,S_c-Lr_{\max}\},
  \qquad
  N_{\mathrm{epoch}}=3\times10^5.
\]
Here $\mathcal C_m$ is the set of training clips for molecule $m$ and
$S_c$ is the length of clip $c$. Algorithm~\ref{alg:training}
gives the training loop. Let $\mathcal T_t$ denote the retained
frame times and $\mathcal V_\nu$ the valid nodes in frame $\nu$.
The visible set in Eq.~\ref{eq:historyupdate} is
\begin{equation}
\mathcal P_\tau =
  \{(\nu,j)\mid \nu\in\mathcal T_t,\ \nu\le\tau,\ j\in\mathcal V_\nu\}.
\label{eq:historyset}
\end{equation}
For valid node indices $i,j$, the flow uses the visibility masks
\begin{equation}
\begin{aligned}
 M^{\rm H}_{(k,i),(v,j)} &= {\bf 1}\{v<k,\ j=i\},\\
 M^{\rm C}_{(k,i),(k',j)} &= {\bf 1}\{k'=k\}.
\end{aligned}
\label{eq:training-masks}
\end{equation}
Each target uses its own current-frame geometry and the encoded
history up to the immediately preceding frame.

\begin{figure}[!htbp]
  \centering
  \includegraphics[width=\textwidth]{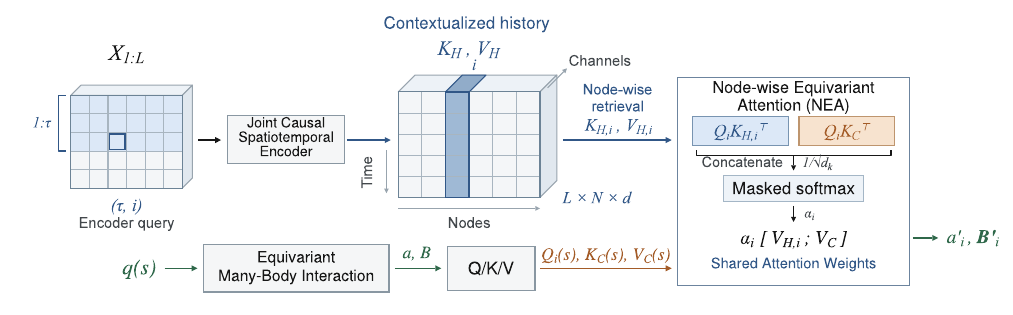}
  \caption{\textbf{History encoding and Node-wise Equivariant
  Attention (NEA).} In the Joint Causal Spatiotemporal Encoder, the
  historical query $(\tau,i)$ sees all valid nodes through frame
  $\tau$. During generation, Equivariant Many-Body Interaction
  updates scalar and vector features from the current configuration
  at every field evaluation. NEA reads the encoded history of
  node $i$ and the features of all valid current nodes. The same weights from one
  masked softmax aggregate scalar and vector values from both sources. The diagram numbers the $L$ retained frames from 1 to $L$, corresponding to frames 0 through $L-1$ in Algorithm~\ref{alg:training}.}
  \label{fig:retrieval}
\end{figure}

\paragraph{Why the targets can be evaluated in parallel.}
Before temporal attention, each history representation at frame $u$
depends on that frame and on the first retained frame used as its
geometric reference. Within an encoder block, the spatial update is
frame-local and the temporal update only reads frames $v\le u$.
Induction over encoder blocks therefore shows that its output at $u$
depends only on $X_0,\ldots,X_u$ and their sampled perturbations.
For target $k$, the history mask selects only entries at $u<k$ and
the current-frame mask confines interactions to $q_{s_k,k}$. For a
fixed set of noise draws and flow times, the parallel evaluation thus gives the
same target field as encoding its prefix separately, with the same
first-frame reference and temporal indices. This construction
trains the first target with one completed frame and the last with
$L$ completed frames.

\subsection{Equivariance of the Vector Field and Sampled Trajectory}
\label{app:equivariance}

\paragraph{Spatial updates.}
The history encoder and flow network use the same Equivariant
Many-Body Interaction block structure, with separate parameters.
In the spatial computations below, coordinates and cell vectors
are expressed in units of $\ell_x$. The displacement from the image
of node $j$ indexed by $n$ to node $i$ is
\begin{equation}
 r_{ij,n}=x_i-(x_j+A n),\qquad n\in\mathbb Z^3 .
\label{eq:images}
\end{equation}
Here $A$ has the cell vectors as columns, and $n=0$ in the
nonperiodic case. Let $\mathcal E_i$ index the edges $e=(i,j,n)$
within the cutoff, with distance $d_e=\|r_{ij,n}\|_2$ and direction
$\hat r_e=r_{ij,n}/\max(d_e,\varepsilon_{\rm mach})$. The zero-image
self edge has $\hat r_e=0$. The cosine envelope $c_e$ and initial
edge feature $E_e$ are
\begin{equation}
\begin{aligned}
c_e &= \tfrac12\bigl(1+\cos(\pi d_e/r_c)\bigr)
           \mathbf 1\{d_e<r_c\},\\
E_e &= \operatorname{MLP}_{\rm rad}(\rho(d_e)),\qquad
\rho_c(d)=\exp\!\bigl[-\beta_c(e^{-d}-\mu_c)^2\bigr],
\end{aligned}
\end{equation}
where $r_c$ is the cutoff radius and $\mu_c,\beta_c$ are learned
radial basis parameters. The radial MLP uses a SiLU hidden layer.
With $\delta x_i$ the displacement from
the first retained frame, the initial vector features are
\begin{equation}
B_i^{(0)}
 = W_{\rm in}([r_i^{\rm ref},\delta x_i])
 +\frac{\sum_{e\in\mathcal E_i}c_e\hat r_e F_{\rm dir}(E_e)^\top}
        {\max(1,\kappa_i)} .
\end{equation}
Here $\kappa_i$ is the number of valid nodes in the nonperiodic
frame or the sum of the envelopes $c_e$ in the periodic
neighborhood. The reference $r_i^{\rm ref}$ is the
centroid-relative position in the first retained frame for
nonperiodic inputs. For periodic inputs it is the $c_e$-weighted
mean edge displacement in that frame, excluding the zero-image
self edge and adding $\varepsilon_{\rm mach}$ to the denominator.
Throughout this paragraph, $F$ denotes a learned affine map and
$W$ a bias-free linear map. Maps of vector features act on
channels, leaving the three Cartesian components as a separate axis.

At each spatial block, $B_i^\star$ denotes the vector input after
optional normalization. When enabled, this rescales the channel
norms at each node to the unit interval while preserving each channel's direction whenever its output is nonzero. With
$n_{i,c}=\max(\|B_{i,:,c}\|_2,\varepsilon_{\rm v})$,
$n_i^-=\min_c n_{i,c}$, and $n_i^+=\max_c n_{i,c}$, the output is
\begin{equation}
B_{i,:,c}^\star
 =\frac{B_{i,:,c}}{n_{i,c}}\,
  \frac{n_{i,c}-n_i^-}{\max(n_i^+-n_i^-,\varepsilon_{\rm v})},
 \qquad \varepsilon_{\rm v}=10^{-12}.
\end{equation}
The first block in each stack uses $B_i^\star=B_i$.
Let $\phi$ denote SiLU, and define
$u_i=F_{\rm n}(\operatorname{LN}_{\rm sp}(a_i))$,
$g_e=\phi(F_{\rm e}(E_e))$, and
$p_e=W_\parallel(B_j^{\star\top}\hat r_e)$.
The spatial layer normalization $\operatorname{LN}_{\rm sp}$ uses
learned affine parameters. Splitting the projected features into heads
$h$ gives the scalar message $m_e$ and two vector gates
$\eta_e,\zeta_e$.
\begin{equation}
\begin{aligned}
w_{e,h}
 &=c_e\,\alpha_h^\top\phi(u_{i,h}+u_{j,h}+g_{e,h}+p_{e,h}),\\
m_e &=\operatorname{concat}_{h}
       \bigl(w_{e,h}\,(u_{j,h}\odot g_{e,h})\bigr),\\
(\eta_e,\zeta_e) &=\operatorname{split}\bigl(\phi(F_{\rm msg}(m_e))\bigr).
\end{aligned}
\end{equation}
The learned head vector $\alpha_h$ defines a score for each edge.
The block adds a residual from the envelope-weighted sum of
messages at the receiving node.
\begin{equation}
\begin{aligned}
a_i^+ &= a_i+\sum_{e\in\mathcal E_i} c_e m_e,\\
B_i^+ &= B_i^\star+\sum_{e\in\mathcal E_i} c_e
        \bigl(B_j^\star\operatorname{diag}(\eta_e)
                 +\hat r_e\zeta_e^\top\bigr).
\end{aligned}
\end{equation}
The cutoff envelope is applied both when computing attention weights
and when aggregating scalar and vector messages.
Thus each vector message carries a neighbor's vector features
and a component along the edge. After aggregation, the node update
uses vector projections $(U_i,Y_i)=\operatorname{split}(W_{\rm uv}(B_i^+))$
and scalar coefficients
$(\lambda_i,\mu_i,\omega_i)=\operatorname{split}(F_{\rm upd}(a_i^+))$,
giving the following residual update. The cubic-norm term follows
LiTEN~\citep{su2026liten}.
\begin{equation}
\begin{aligned}
a_{i,c}' &= a_{i,c}^+ + \lambda_{i,c}
   \left[(\|Y_{i,:,c}\|_2^2+10^{-8})^{3/2}
           + U_{i,:,c}^\top Y_{i,:,c}\right]+\mu_{i,c},\\
B_i' &= B_i^+ + U_i\operatorname{diag}(\omega_i).
\end{aligned}
\end{equation}
In all but the last block of each stack, the edge feature also
receives a residual update. We apply the separately learned
projections $U_e=W_{\rm rec}(B_i^\star)$ and
$Y_e=W_{\rm send}(B_j^\star)$ to the receiver and sender vector
features, respectively. Let $T_e$ collect the channelwise cross-product
contractions in Eq.~\ref{eq:transverse-coupling}, which vanish for
the zero-image self edge. The projector form of Eq.~\ref{eq:transverse-coupling} applies to unit edge directions. The edge update is
\begin{equation}
 E_e' = E_e+\phi(F_{\rm f}(E_e))\odot W_{\rm c}(T_e).
\end{equation}
The contraction $T_{e,c}$ couples the components perpendicular
to the edge, complementing the along-edge projection in the
message score.

\paragraph{Equivariance.}
For $g=(R,b)$ with $R\in\mathrm{SO}(3)$, the coordinates change
to $Rx_i+b$ and the periodic cell matrix changes to $RA$. Node
attributes, frame indices, and $\Delta t$ are invariant.
The edge displacement in Eq.~\ref{eq:images} transforms as
\begin{equation}
 (Rx_i+b)-(Rx_j+b+RA n)=R r_{ij,n}.
\end{equation}
Distances, envelopes, and neighborhood membership are invariant.
The edge directions and both vector inputs to the linear map in $B_i^{(0)}$ rotate by
$R$. The initial scalar features use node attributes, squared
displacements and the time embedding, all invariant under $g$.
Vector normalization uses channel norms alone. Along-edge
projections, transverse contractions, and the dot products and
norms of the node residual are invariant. In particular,
rotations in $\mathrm{SO}(3)$ rotate both cross products in
$T_{e,c}$ by $R$. Hence the spatial messages and residuals
combine equivariant vectors with invariant weights, preserving
the transformation laws of both feature types.

\textit{Temporal attention, NEA, and readout.}\quad
The queries and keys are projections of invariant scalar channels.
Their rotary temporal embeddings \citep{su2024roformer} depend on
frame indices, so the logits and the masks are invariant under $g$.
The same argument holds for the concatenated history and
current-frame logits in Eq.~\ref{eq:retrieval}. If $V_j$ is a vector
value and $\alpha_j$ its attention weight, then
\begin{equation}
 \sum_j\alpha_j(RV_j)=R\sum_j\alpha_j V_j .
\end{equation}
Thus temporal attention and the history projections preserve the
scalar and vector transformation laws. In Eq.~\ref{eq:readout},
the coefficient for vector channel $c$ is
\begin{equation}
\beta_{i,c}\!\left(a_i^{(D_{\rm F})}\right)
  =\ell_x w_c
   \left[G\!\left(\operatorname{LN}
     \bigl(a_i^{(D_{\rm F})}\bigr)\right)\right]_c .
\end{equation}
Here $\operatorname{LN}$ is scalar layer normalization, $G$ is
the scalar gating network, $w_c$ is the learned weight of the
bias-free projection over vector channels, and $\ell_x$ restores
the original coordinate units. These coefficients are invariant.
By induction through the encoder and flow blocks, all input
vectors of the readout rotate by $R$, yielding
Eq.~\ref{eq:equivariance}.

\textit{Source and flow integration.}\quad
The distribution of $R\epsilon_k$ equals that of $\epsilon_k$ for
isotropic Gaussian coordinate noise. Therefore the source about
$gX_{t_k}$ is the push-forward by $g$ of the source about $X_{t_k}$.
For an equivariant field, a midpoint stage commutes with $g$ by
$g(q+\lambda v)=gq+\lambda Rv$. Induction over the steps in
Appendix~\ref{app:rollout} gives an equivariant endpoint for each
rotated noise draw. Appending the endpoint to the history and
retaining the latest frames also commute with $g$. Repeating these
operations yields the equivariance of the joint distribution of
the generated trajectory.

\section{Dataset and Evaluation Protocols}
\label{app:protocols}

\subsection{MD17}
We follow LaM-SLidE's MD17 preprocessing, splitting protocol, and forecasting
setup \citep[Section~4.4 and Appendix~E.1]{sestak2025lamslide}.
We split each trajectory chronologically in a 60/20/20 ratio, retain
all atoms, and subsample to a 5~fs grid. Each of the eight molecules
provides 5,000 training, 1,000 validation, and 1,000 test clips of 30 frames.
We use the first ten frames to forecast the next twenty (100~fs).

\subsection{MD22 and CMU MoCap}
\label{app:md22-cmu}
Both datasets use GSE-Flow's forecasting setup with ten observed and
ten predicted frames \citep[Section~4]{wu2026gse}.

\paragraph{MD22.}
To ensure a rigorous and fair comparison, we follow the
\href{https://github.com/NanzheHuang/FMN/blob/b89af4d0df30e1a15b2da61c9ddcc0aeb1e9c923/data/md22/dataset.py}{standardized data partitioning protocol}
established by FMN \citep{huang2026fmn} and explicitly adopted by
GSE-Flow \citep[Appendix~C]{wu2026gse}.
Each system contributes up to 500 training, 2,000 validation, and
2,000 test clips, matching the limits reported by GSE-Flow.
Each 20-frame clip contains heavy-atom coordinates at 10~fs intervals.
Within each system, the training, validation, and test splits use
disjoint window start indices. No complete forecasting example
(10 observed frames followed by 10 target frames) appears in more
than one split. Windows with different starts can share individual
frames, including prediction targets.

\paragraph{Temporal Proximity Analysis.}
For each MD22 test clip, we compute the minimum absolute difference
between its start time and those of all training clips from the same
system. Each clip spans 190~fs, so a minimum difference greater than
190~fs indicates complete temporal separation from all training clips.
Table~\ref{tab:md22-proximity} reports ADE and FDE by start-time difference.

\begin{table}[!htbp]
  \renewcommand{\thetable}{\thesection.1}
  \caption{\textbf{GeoTempo forecasting errors by temporal proximity on MD22.}
  Each cell gives ADE/FDE in $10^{-2}\,\angstrom$ and the number of
  test clips $n$. The bins include all 9,944 test clips.
  A dash indicates an empty bin.}
  \label{tab:md22-proximity}
  \addtocounter{table}{-1}
  \centering
  \small
  \setlength{\tabcolsep}{3pt}
  \newcommand{\clipscore}[2]{\begin{tabular}{@{}c@{}}#1\\{\footnotesize $n=#2$}\end{tabular}}
  \begin{tabular*}{\textwidth}{@{\extracolsep{\fill}}l*{6}{c}@{}}
    \toprule
    & \multicolumn{6}{c}{Minimum absolute difference in clip start times (fs)} \\
    \cmidrule(lr){2-7}
    System & 1--5 & 6--10 & 11--50 & 51--100 & 101--190 & $>190$ \\
    \midrule
    AT--AT
      & \clipscore{3.23/5.16}{588} & \clipscore{3.31/5.29}{401} & \clipscore{3.53/5.73}{974}
      & \clipscore{4.19/7.22}{37} & --- & --- \\
    \addlinespace
    AT--AT--CG--CG
      & \clipscore{3.10/4.87}{697} & \clipscore{3.20/5.03}{276} & \clipscore{3.37/5.31}{213}
      & --- & --- & --- \\
    \addlinespace
    Ac--Ala$_3$--NHMe
      & \clipscore{4.59/7.17}{145} & \clipscore{4.60/7.28}{122} & \clipscore{4.81/7.60}{774}
      & \clipscore{5.20/8.25}{498} & \clipscore{5.69/9.32}{326} & \clipscore{6.12/10.34}{135} \\
    \addlinespace
    DHA
      & \clipscore{5.19/8.44}{164} & \clipscore{5.24/8.67}{144} & \clipscore{5.51/9.10}{837}
      & \clipscore{6.33/10.65}{504} & \clipscore{7.27/12.69}{279} & \clipscore{7.65/13.72}{72} \\
    \addlinespace
    Buckyball catcher
      & \clipscore{1.64/2.57}{443} & \clipscore{1.65/2.56}{26} & \clipscore{1.61/2.43}{4}
      & --- & --- & --- \\
    \addlinespace
    Double-walled nanotube
      & \clipscore{2.12/3.44}{279} & \clipscore{2.21/3.35}{6} & ---
      & --- & --- & --- \\
    \addlinespace
    Stachyose
      & \clipscore{5.02/7.77}{428} & \clipscore{5.13/7.92}{320} & \clipscore{5.49/8.52}{1{,}037}
      & \clipscore{6.77/10.74}{201} & \clipscore{8.20/13.73}{14} & --- \\
    \bottomrule
  \end{tabular*}
\end{table}

On five of the seven systems, prediction errors generally increase
with the start-time difference. GeoTempo maintains ADE below
$0.08\,\angstrom$ and FDE below $0.14\,\angstrom$ on the temporally
disjoint test clips of Ac--Ala$_3$--NHMe and DHA.

\paragraph{CMU MoCap.}
We use GSE-Flow's 31-joint Walk (Subject 35) and Basketball
(Subject 102) splits \citep{cmumocap,wu2026gse}, with up to 3,000
training, 600 validation, and 600 test clips per subset.
We subsample the original trajectories at a stride of five frames.
We train separate models for the two subsets and advance one frame
per transition on the preprocessed grid.
We report errors in $10^{-1}$ of the native coordinate unit, as in
Table~3 of \citet{wu2026gse}.

\subsection{Forecasting Metrics}
We initialize the rollout from the observed frames and append each
generated frame to the history before predicting the next. We draw
five GeoTempo continuations for each test clip. For clip $b$, draw $j$, and
forecast lead $k$, we compute the Euclidean distance to the reference
in the dataset coordinate frame and average over the valid nodes
$\mathcal I_b$. With $B$ clips, $R=5$ draws, and $K$ forecast frames,
\begin{equation}
\begin{aligned}
d_{bjk}&=\frac{1}{|\mathcal I_b|}
\sum_{i\in\mathcal I_b}
\left\|\widehat{x}_{bjki}-x_{bki}\right\|_2,\\
\operatorname{ADE}&=\frac{1}{BRK}\sum_{b,j,k}d_{bjk},\qquad
\operatorname{FDE}=\frac{1}{BR}\sum_{b,j}d_{bjK}.
\end{aligned}
\end{equation}
We first compute these scores for each molecular system, then average
system scores with equal weights to obtain the reported macro-averages.
Molecular displacement errors are computed in angstroms and displayed
in Tables~\ref{tab:md17}, \ref{tab:md22}, \ref{tab:ablation}, and~\ref{tab:md17-leads} in units of $10^{-2}\,\angstrom$. Figure~\ref{fig:md17-forecast-leads} shows errors in \AA{}.

\section{Periodic Evaluation Details}
\label{app:periodic}

\subsection{Reference Trajectory and Rollout Alignment}
\label{app:lps-alignment}

We use the public 700~K \lps{} AIMD trajectory in a 128-atom
$1\times2\times2$ supercell along the conventional $a,b,c$ axes
\citep{wood2020trajectories}. Its 50,056 frames on a 1~fs grid are
split chronologically into 25,000 training, 5,000 validation, and
20,056 test frames. We unwrap each split by accumulating minimum-image
displacements in the fixed orthorhombic cell with side lengths
$(12.78,15.74,12.04)\,\angstrom$.

The three GeoTempo rollouts in Figure~\ref{fig:lps} (seeds 2026--2028) share
eight observed frames from 30.000 to 30.035~ps on a 5~fs grid
($m_0=L=8$). Each produces 4,000 frames at that interval. We match
all generated timestamps from 30.040 to 50.035~ps to the held-out
AIMD reference. The checkpoint used for these rollouts was trained
with Gaussian source scale $\sigma=0.1\,\angstrom$ and maximum
history perturbation scale $\gamma=0.05\,\angstrom$.

The three MACE-MPA-0 runs start at the same 30.035~ps AIMD
configuration in the fixed cell. For each run, we draw
Maxwell--Boltzmann velocities independently at 700~K
(seeds 2026--2028), remove center-of-mass momentum, and rescale to
700~K. We use the Nos\'e--Hoover chain NVT integrator in ASE 3.28.0
with a 100~fs thermostat damping time and a 1~fs integration step.
We record each 20~ps trajectory at the same 5~fs timestamps as the
GeoTempo rollouts.

\subsection{Local Structure}

We compute partial RDFs for P--S, Li--S, and Li--Li with
minimum-image distances and bins of width $0.05\,\angstrom$ up to
$6\,\angstrom$. For species $A,B$ and a radial bin $j$, let
$H_{AB,j}$ be the number of pair distances in the bin summed over
the $F$ evaluated frames. With cell volume $V$, shell volume
$\Delta V_j$, and $M_{AB}$ distinct pairs per frame, the RDF value
in the bin is
\begin{equation}
 g_{AB,j}=\frac{V\,H_{AB,j}}{F\,M_{AB}\,\Delta V_j}.
\end{equation}
Here $M_{AB}=N_A N_B$ for different species and
$M_{AA}=N_A(N_A-1)/2$ for same-species pairs. We locate each
first-shell peak at the bin center with the largest RDF value in
the search interval. These intervals are 1.7--2.4~\angstrom{} for
P--S, 1.8--3.0~\angstrom{} for Li--S, and 2.6--4.1~\angstrom{} for
Li--Li.

\subsection{Lithium Displacement and MSD}

\begin{figure}[!htbp]
  \centering
  \includegraphics[width=.50\linewidth]{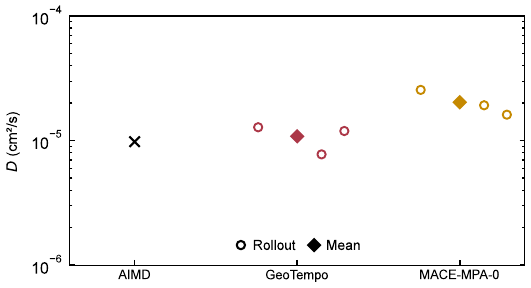}
  \caption{\textbf{Lithium diffusivity in \lps{} at 700~K.}
  Diffusivities are estimated from the MSD slope over 5--10~ps lags
  and shown on a logarithmic scale. The cross marks the AIMD estimate.
  Open circles show individual trajectory estimates and diamonds
  show model means.}
  \label{fig:lps-diffusivity}
\end{figure}

Let $y_{ki}$ be the unwrapped coordinate of lithium atom $i$ in
frame $k$, measured relative to the instantaneous centroid of the
phosphorus and sulfur atoms. At a lag of $\ell$ frames
($\tau=\ell\Delta t$, with $\Delta t=5$~fs), the estimator averages over all admissible
time origins and all $N_{\rm Li}$ lithium atoms,
\begin{equation}
 \operatorname{MSD}(\tau)=\frac{1}{N_{\rm Li}(F-\ell)}
   \sum_{k=1}^{F-\ell}\sum_{i=1}^{N_{\rm Li}}
   \left\|y_{k+\ell,i}-y_{ki}\right\|_2^2 .
\end{equation}
For the displacement distributions at 1 and 10~ps, we histogram
the corresponding displacement magnitudes in $0.1\,\angstrom$
bins and normalize to unit integral. Each generated trajectory
contributes equally to the mean curves for its model in
Figure~\ref{fig:lps}.

We estimate lithium diffusivity from one sixth of the fitted MSD slope
\citep{nam2025liflow}. For each trajectory, we fit
$\operatorname{MSD}(\tau)=a+b\tau$ by least squares over lags from
5 to 10~ps, using the latter half of the lag range in
Figure~\ref{fig:lps}c. The points in Figure~\ref{fig:lps-diffusivity} show
$D=b/6$ for this finite interval. With fit windows of 2--10~ps
and 7--10~ps, the mean GeoTempo estimates are 14.7\% and 8.6\%
above the corresponding AIMD estimates, respectively.
For MACE-MPA-0, the mean temperatures across the first 1~ps fall
between 684 and 692~K, and the means over the remaining 19~ps
fall between 698 and 704~K. Recomputing the MSD on the final 19~ps
with the same 5--10~ps fitting window gives a mean diffusivity of
$1.96 \times 10^{-5}\,\mathrm{cm^2\,s^{-1}}$, compared with
$2.03 \times 10^{-5}\,\mathrm{cm^2\,s^{-1}}$ over the full interval
shown in Figure~\ref{fig:lps-diffusivity}.

\subsection{Summary Statistics}

Table~\ref{tab:lps-stats} summarizes local structure and lithium motion
in the matched AIMD trajectory and the GeoTempo and MACE-MPA-0 trajectories.

\begin{table}[!htbp]
  \caption{\textbf{Structural and transport statistics for \lps{}.}
  For each model, we locate the first peaks of the mean RDF curves
  and average the per-trajectory MSD and diffusivity estimates.
  $D$ is estimated from the MSD slope over 5--10~ps lags
  and reported in units of $10^{-5}\,\mathrm{cm^2\,s^{-1}}$.
  AIMD is evaluated on the same timestamps.}
  \label{tab:lps-stats}
  \centering
  \small
  \begin{tabular*}{\textwidth}{@{\extracolsep{\fill}}lrrrrrrr@{}}
    \toprule
    & \multicolumn{3}{c}{First RDF peak ($\angstrom$)}
      & \multicolumn{3}{c}{Li MSD ($\angstrom^2$)} & \\
    \cmidrule(lr){2-4}\cmidrule(lr){5-7}
    Source & P--S & Li--S & Li--Li
      & 1~ps & 5~ps & 10~ps & $D$ \\
    \midrule
    AIMD & 2.025 & 2.425 & 3.475 & 1.48 & 3.91 & 6.79 & 0.98 \\
    GeoTempo (mean) & 2.025 & 2.375 & 3.625 & 1.71 & 4.75 & 7.90 & 1.08 \\
    MACE-MPA-0 (mean) & 2.075 & 2.425 & 3.425 & 2.16 & 6.98 & 13.10 & 2.03 \\
    \bottomrule
  \end{tabular*}
\end{table}

\section{Inference Efficiency}
\label{app:efficiency}

\subsection{Attention Work and Stored States}

Let $N$ be the number of valid nodes, $m$ the number of retained
frames, and $d$ the total channel width across heads. Counts below
are for a single unpadded sample and exclude local spatial message-passing
operations. In each history-encoder block the causal mask permits
$N^2m(m+1)/2$ query--key pairs. The dense encoder operates on the
$mN$ tokens at once, with $O(dN^2m^2)$ attention work. The encoder
is run once per generated frame.

The flow computes current-frame scores by batching the $N$-by-$N$
products over target frames. It computes historical scores by
batching over node identities, so each query produces $m$ historical
scores, then concatenates the two sets before normalization. At
inference the resulting attention work is $O(d(N^2+Nm))$ per field
evaluation and block. For a 128-node cell with $m=8$, this is 17,408
scores per head per flow block and field evaluation, compared with 147,456 for Dense Attention.
During training, evaluating the $L$ targets together computes
$LN^2+NL^2$ scores per head in a block. Of the $NL^2$ historical
scores, $NL(L+1)/2$ are visible under the causal mask.

For each flow block the cache stores one scalar key and one scalar
value of width $d$ and one vector value of shape $3\times d$ per
historical token. Across $D_{\rm F}$ flow blocks this is
$5D_{\rm F}mNd$ entries. The history coordinates and their cached
representations scale with $m\le L$, independently of how many
frames have been generated. The returned coordinate trajectory
uses $3KN$ entries for $K$ generated frames.

\subsection{H100 Rollout Benchmark}

\paragraph{Benchmark setup.}
For each MD17 molecule, we time a complete autoregressive rollout on one
NVIDIA H100 GPU in FP32. We sample 256 test clips without
replacement and use the first $B$ clips for each batch size
$B\in\{1,16,32,64,128,256\}$. Given ten observed frames, the model
generates 20 frames per clip using 20 midpoint steps per frame
(800 flow evaluations per batch). We encode the history once per
generated frame and reuse its keys and values throughout the solve.

For this benchmark, we capture the flow network in a CUDA graph once
per rollout. All atom pairs within a molecule remain candidates, and
we recompute distances, directions and cutoff weights at each solver
stage. We load the EMA weights and transfer inputs to the GPU before
timing. Wall-clock time includes graph capture, history encoding and
updates, and ODE integration. We synchronize the GPU at both ends of
each timed rollout. For each setting, we run three warmup rollouts
followed by three timed rollouts and report the median latency and
the median peak GPU memory allocated by PyTorch.
Throughput is $20B$ divided by the median time in seconds.

\begin{figure}[!ht]
  \centering
  \includegraphics[width=\textwidth]{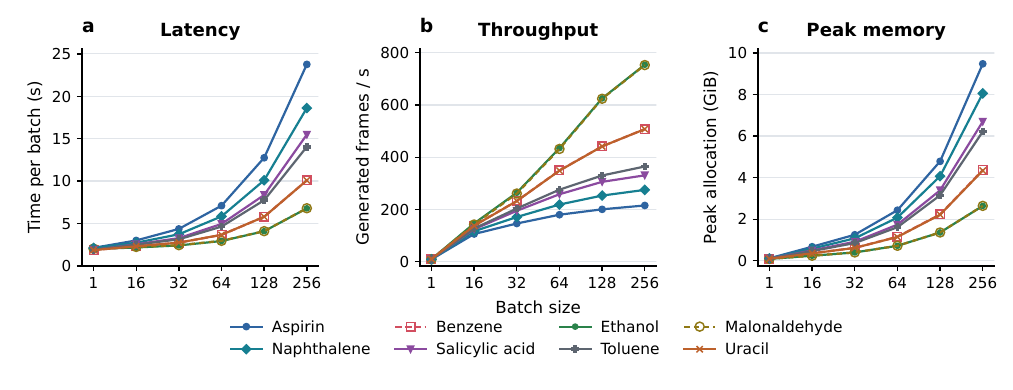}
  \caption{\textbf{Inference Efficiency and Batch Scalability on MD17.}
  We use CUDA graph replay to generate 20 frames from ten observed
  frames per clip. The panels show (a) batch latency, (b) throughput
  and (c) peak GPU memory allocated by PyTorch. Curves nearly overlap
  for the two nine-atom molecules (ethanol and malonaldehyde) and
  the two twelve-atom molecules (benzene and uracil).}
  \label{fig:md17-efficiency}
\end{figure}
\FloatBarrier

\paragraph{Batch scaling.}
For aspirin, increasing the batch size from 1 to 256 raises throughput
from 9.37 to 215.51 generated frames per second. Median batch latency
increases from 2.13 to 23.76~s and peak allocated memory from
0.12 to 9.47~GiB. At batch size 256, the two nine-atom molecules,
ethanol and malonaldehyde, reach 753.91 and 752.57 frames per second,
respectively, with a peak allocation of 2.64~GiB each.
Figure~\ref{fig:md17-efficiency} shows the full sweep for all eight molecules.

\end{document}